\documentclass{article}
\usepackage{microtype}
\usepackage{graphicx}
\usepackage{booktabs}
\usepackage{multirow}
\usepackage{amsmath,amssymb}
\usepackage{hyperref}
\PassOptionsToPackage{preprint}{icml2027}
\usepackage{icml2027}
\usepackage{etoolbox}
\makeatletter
\ifdefined\ispreprint
  \renewcommand{\ICML@preprint}{\textit{Preprint.}}
  \ifdefined\pdfinfoomitdate\pdfinfoomitdate=1\relax\fi
  \patchcmd{\printAffiliationsAndNotice}
    {{ }Correspondence to: \icmlcorrespondingauthor@text.}
    {}{}{\PackageError{WorldMemory}{Unexpected ICML author-note format}{}}
  \let\icmlcorrespondingauthor@text\@empty
\fi
\g@addto@macro\UrlBreaks{\do\0\do\1\do\2\do\3\do\4\do\5\do\6\do\7\do\8\do\9\do\a\do\b\do\c\do\d\do\e\do\f}
\newlength{\wmTableWidth}
\newcommand{\rowband}{\leavevmode\smash{\rlap{\kern-\tabcolsep\color{wmshade}\rule[-\dp\@arstrutbox]{\wmTableWidth}{\dimexpr\ht\@arstrutbox+\dp\@arstrutbox\relax}}}}
\makeatother
\definecolor{wmshade}{RGB}{233,242,239}
\newcommand{\specialist}{\ensuremath{^{\dagger}}}
\newcommand{\researchquestion}[1]{%
  {\raggedright\noindent\textbf{#1}\par}%
  \nobreak
  {\setlength{\parskip}{.25\parskip}\noindent}\ignorespaces}
\hypersetup{pdftitle={WorldMemory: Unifying Recall and Prediction in World Action Models}}
\ifdefined\ispreprint
  \hypersetup{pdfsubject={Preprint}}
\fi
\icmltitlerunning{WorldMemory: Unifying Recall and Prediction in World Action Models}
\begin{document}
\twocolumn[
\icmltitle{WorldMemory: Unifying Recall and Prediction in World Action Models}
\ificmlshowauthors
\icmlsetsymbol{lead}{\textdagger}
\icmlsetsymbol{corresponding}{\textdaggerdbl}
\begin{icmlauthorlist}
  \icmlauthor{Jiahao Liu}{ia,ucas}%
  \icmlauthor{Yupeng Zheng}{ia,lead}%
  \icmlauthor{Chaoyue Li}{ia}%
  \icmlauthor{Yuhang Zheng}{nus}%
  \icmlauthor{Zhongpu Xia}{anyverse,lead}%
  \icmlauthor{Haoran Li}{ia,ucas,corresponding}%
  \icmlauthor{Dongbin Zhao}{ia,ucas}%
\end{icmlauthorlist}
\icmlaffiliation{ia}{SKL-MAIS, Institute of Automation, Chinese Academy of Sciences, \mbox{Beijing}, China}
\icmlaffiliation{ucas}{School of Advanced Interdisciplinary Sciences, University of Chinese Academy of Sciences, \mbox{Beijing}, China}
\icmlaffiliation{nus}{National University of Singapore, Singapore}
\icmlaffiliation{anyverse}{\mbox{Anyverse Dynamics}, Beijing, China}
\else
\begin{icmlauthorlist}
  \icmlauthor{Anonymous Authors}{anon}
\end{icmlauthorlist}
\icmlaffiliation{anon}{Anonymous Institution}
\icmlcorrespondingauthor{Anonymous Author}{anon.email@domain.com}
\fi
\icmlkeywords{world action models, robot manipulation, native memory, historical recall}
\vskip 0.3in
]
\printAffiliationsAndNotice{\textsuperscript{\textdagger}\,Project leaders.\quad
  \textsuperscript{\textdaggerdbl}\,Corresponding author.\space}

\begin{abstract}
World action models (WAMs) generate robot actions while predicting how these actions will change the scene.
Nearly identical scenes may call for very different actions depending on what happened earlier.
In long-horizon manipulation, a robot may need to keep an event in memory to choose the right action many steps later.
During the intervening steps, a WAM can accurately predict scene changes and act correctly yet fail to retain the information needed for that decision.
To address this problem, we introduce \textbf{WorldMemory}, an efficient WAM with native memory, in which a single visual diffusion transformer (World DiT) unifies historical recall and future prediction.
The World DiT updates its memory recurrently based on the current observation.
During training, it uses the same memory to predict future scenes and reconstruct video clips from different points in the past.
Past observations thus provide direct supervision for memory updates, helping to reduce forgetting over long interactions.
We also use roughly 3,500 hours of diverse robot manipulation trajectories for memory pretraining.
At inference, the model reads a fixed number of memory tokens to predict future scenes and generate actions without recall queries, so the cost of processing history per decision does not grow with trajectory length.
\mbox{\textbf{WorldMemory}} achieves task success rates of \textbf{86.67\%} on \mbox{RMBench} and \textbf{82.46\%} on RoboMemArena, surpassing the strongest baseline on \mbox{each benchmark}.
Across four real-world manipulation tasks, it achieves a mean success rate of \textbf{70.83\%}, outperforming the strongest baseline by \textbf{30 percentage points}.
\ifdefined\ispreprint
  \href{https://liujiahao2077.github.io/WorldMemory.github.io/}{Project~page}.
\else
  \href{https://worldmemory-anonymous.github.io/}{Project~page}.
\fi
\end{abstract}

\section{Introduction}
\begin{figure*}[!t]
  \centering
  \includegraphics[width=.92\textwidth]{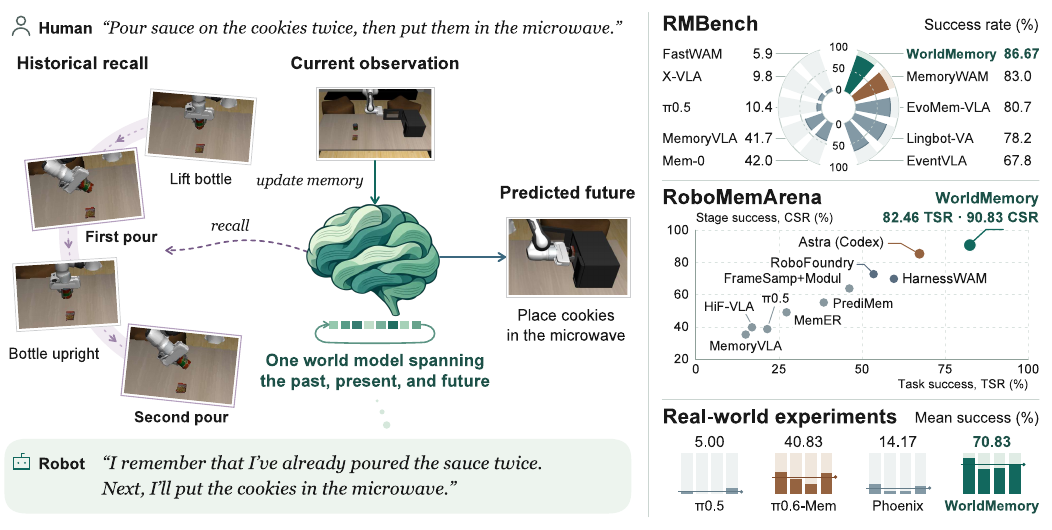}
  \caption{After each pour, the robot brings the bottle back upright.
WorldMemory uses its memory of earlier interactions to decide when to put the cookies in the microwave.}
  \label{fig:teaser}
\end{figure*}

Reactive vision-language-action models (VLAs) must choose actions based on the current observation and instruction, even when neither reveals what the robot has already done \citep{pmlr-v229-zitkovich23a,pmlr-v305-black25a,pmlr-v270-kim25c}.
World action models (WAMs) go further by learning to predict how those actions will change the scene \citep{li2026causalworldmodelingrobot,liu2026walalearningexecutablelatent,yuan2026fastwamworldactionmodels,zheng2026phoenixlearningscenestructure}.
Yet knowing what an action will do may not tell the robot whether to repeat it.
In Figure~\ref{fig:teaser}, a robot instructed to pour sauce twice sees nearly the same scene after each pour.
It must pour again after the first and set the bottle down after the second.
Even a short task can thus require memory.
In longer tasks, many decisions may separate an event from the action that depends on it \citep{chen2026rmbenchmemorydependentroboticmanipulation}.
How can a WAM use its growing history of interactions to distinguish task stages that look alike but call for different actions?

To resolve this ambiguity, many robot policies revisit earlier observations.
Processing densely sampled raw video frames becomes more expensive as the trajectory grows \citep{torne2026memmultiscaleembodiedmemory}.
Caching keys and values avoids recomputation \citep{li2026causalworldmodelingrobot}, but attending to the full cache still costs more with each frame \citep{yang2026memorywamefficientworldaction}.
Compressing each frame into fewer tokens slows this growth at the risk of losing fine detail \citep{yang2026memorywamefficientworldaction}.
Sampling frames more sparsely can miss a brief event altogether \citep{torne2026memmultiscaleembodiedmemory}.
Selecting keyframes to capture such events requires anticipating which views will matter later \citep{ICLR2026_9da515b1}.
A memory bank lets the policy defer that choice until retrieval \citep{ICLR2026_1fa3d6cc,ShahR-RSS-26}, but a visually similar frame may come from the wrong stage of the task.
The challenge is to limit the cost per decision while preserving the cues that distinguish one stage from another.

A recurrent policy can keep this cost constant by updating a fixed-size memory with each observation \citep{NEURIPS2022_47e28862}.
Yet each update can overwrite traces of an earlier event \citep{Fang_2019_CVPR}.
If the event matters only beyond a WAM's current prediction horizon, forgetting it may barely affect the losses for action generation and future prediction.
When the robot finally needs that information, it may choose an action that looks plausible in the current scene but violates the instruction.
What training signal can help a WAM remember an event until the robot needs to act on it?

\begin{samepage}
The same video that teaches a WAM to predict the future can also teach it what to remember.
Building on this idea, we introduce \mbox{\textbf{WorldMemory}}, a WAM with native memory.
During training, the model uses its memory to predict future scenes and reconstruct clips from earlier in the same trajectory.
We call this reconstruction task \emph{historical recall}.
Forgetting what happened in a sampled clip can increase the recall loss long before the robot needs that information to act.
Minimizing this loss helps the model preserve information about past events as it incorporates new observations, reducing forgetting across successive updates.
\par\end{samepage}

At each decision, the visual diffusion transformer (World DiT) updates a fixed set of tokens that serve as the robot's \emph{native memory}.
A learned gate controls how much of each token to retain as the World DiT incorporates the current views.
The same World DiT draws on these tokens to reconstruct past clips and predict future ones.
Both tasks share the layers and output head used to denoise visual latents.
During training, we sample clips from different parts of the observed trajectory and encode each clip's timing in a separate recall query.
This lets the World DiT reconstruct different moments from a single memory state.
The action diffusion transformer (Action DiT) also reads these memory tokens, along with the World DiT's visual features, to generate actions.
All three objectives thus shape what the World DiT retains across decisions.

Each demonstration supplies its own recall targets, allowing us to pretrain WorldMemory on roughly 3,500 hours of diverse robot manipulation trajectories \citep{Tian_2026_CVPR} without labeling which events the robot should \mbox{remember.}
\mbox{This pretraining} strengthens the World DiT's ability to jointly model the past, present, and future.
Historical recall shapes the World DiT's native memory throughout training, while future prediction and action generation read that memory directly without attending to the recall queries.
At inference, the robot can therefore act on this memory without any recall queries.
With a fixed set of memory tokens and a fixed number of training-only recall queries, the model's per-decision cost of processing history is independent of trajectory length in both training and inference.

Our main contributions are as follows:
\begin{itemize}
  \item We introduce \textbf{WorldMemory}, an efficient WAM with native memory.
  The World DiT updates a fixed set of memory tokens through a learned gate, keeping the per-decision cost of processing history independent of trajectory length.
  \item We unify \textbf{historical recall and future prediction} in a single World DiT.
  Reconstructing past clips directly supervises memory updates, helping to reduce forgetting and enabling large-scale memory pretraining on robot demonstrations.
  \item We show that WorldMemory excels at long-horizon memory tasks.
  On \mbox{RMBench}, it achieves \textbf{86.67\%} success, exceeding the strongest baseline by \textbf{3.67} percentage points.
  On RoboMemArena, its success rate reaches \textbf{82.46\%}, a lead of \textbf{15.15} percentage points.
  Across four real-world tasks, it averages \textbf{70.83\%} success, \textbf{30} percentage points above \mbox{\(\pi_{0.6}\)-Mem}.
\end{itemize}

\section{Related Work}\label{sec:related}
\subsection{World Modeling in World Action Models}
World models help robots anticipate the effects of their actions.
A robot can plan in the latent space of a learned dynamics model \citep{pmlr-v97-hafner19a} or follow a sequence of visual goals generated by a video model \citep{NEURIPS2023_1d5b9233,pmlr-v235-zhou24f}.
Video prediction also provides a training signal for learning manipulation policies from demonstrations \citep{ICLR2024_2c37c5bc}.

WAMs bring future prediction and action generation together in a single model.
LingBot-VA jointly models the temporal evolution of visual observations and robot actions \citep{li2026causalworldmodelingrobot}.
Fast-WAM shows that learning to predict future observations benefits policy learning even when video generation is omitted at inference \citep{yuan2026fastwamworldactionmodels}.
Phoenix further enriches the visual prediction targets by incorporating representations of scene structure alongside appearance features \citep{zheng2026phoenixlearningscenestructure}.

These approaches share a common objective of modeling how the world will evolve through interaction.
We argue that the history of these interactions is also part of the world a WAM should learn to model.
In WorldMemory, past observations therefore serve as training targets alongside future observations.
The same World DiT learns to reconstruct past experiences from memory and predict future scenes.

\subsection{Memory Mechanisms in Robot Policies}
Agents can store experiences in memory and retrieve them later in response to a cue \citep{Graves_2016,pmlr-v80-ritter18a}.
Embodied agents use this ability to revisit earlier views or retrieve parts of a trajectory \citep{Fang_2019_CVPR,NEURIPS2021_ed519dac}.
In manipulation, a robot may need to remember where it last saw an object or which steps of an instruction it has completed \citep{chen2026rmbenchmemorydependentroboticmanipulation,robomemarena2025}.

One way to preserve this information is to select which observations to store or retrieve.
MemoryVLA consolidates perceptual and semantic features in a memory bank \citep{ICLR2026_1fa3d6cc}.
MemER selects keyframes for a high-level policy \citep{ICLR2026_9da515b1}, while HALO uses questions about past events to supervise retrieval \citep{ShahR-RSS-26}.
EventVLA predicts which intermediate views to retain \citep{yang2026eventvla}.
MemoryWAM preserves selected frames as anchors and compresses the features of intervening frames \citep{yang2026memorywamefficientworldaction}.

Recurrent models carry information forward by updating an internal state \citep{NEURIPS2022_47e28862}.
What they learn to retain across updates depends in part on the training objective.
In WorldMemory, we use clips from earlier in the robot's trajectory as targets for historical recall.
Reconstructing these clips trains the World DiT to preserve information that may become relevant many decisions later.

\section{Method}
\label{sec:method}
\begin{figure*}[!t]
  \centering
  \includegraphics[width=\textwidth]{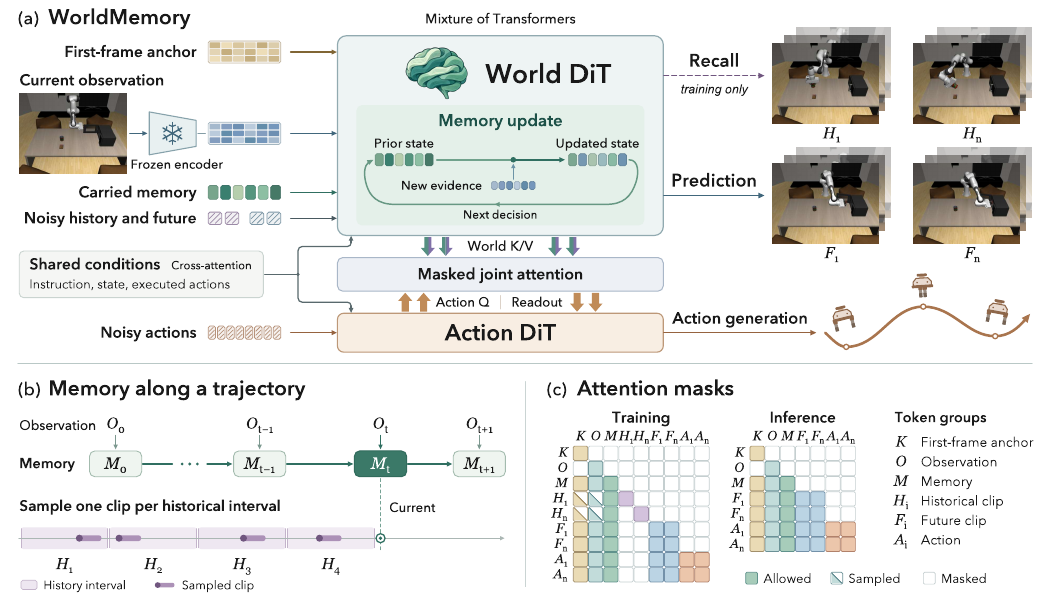}
  \caption{(a) The World DiT updates memory and uses it for historical recall and future prediction. The Action DiT reads the world features to generate actions. (b) We sample past clips across the observed trajectory. (c) At inference, we remove historical recall queries while keeping all other attention connections unchanged.}
  \label{fig:framework}
\end{figure*}

As shown in Figure~\ref{fig:framework}, WorldMemory combines two diffusion transformers \citep{Peebles_2023_ICCV} in a Mixture-of-Transformers (MoT) architecture \citep{liang2025mixtureoftransformers}.
The World DiT updates its native memory with each observation and uses it to predict future scenes.
The Action DiT generates actions from the same memory and the visual features used for prediction.
During training, the World DiT also reconstructs past clips from memory.
A past observation can thus supervise the memory update even when it has no bearing on the next action.

\subsection{Native Memory in the World DiT}
At decision \(t\), we apply a frozen visual encoder \(E\) to each camera view independently.
We concatenate Wan visual latents with Phoenix features that capture scene structure \citep{wan2025wanopenadvancedlargescale,zheng2026phoenixlearningscenestructure}.
Both transformers receive the instruction, the robot state, and the most recently executed actions through cross-attention.

We keep the encoded first frame from the main camera as a fixed visual anchor for the initial scene.
The incoming memory \(M_{t-1}\) represents what has happened since then.
For example, the anchor can show where the bottle stood at the start of the task, while memory can track how many times the robot has poured the sauce.
We represent \(M_{t-1}\) with 128 tokens, each of dimension 3,072.

\paragraph{Gated memory update.}
Starting in the first World DiT block, the memory tokens attend to the current views, the first-frame anchor, and one another.
The attention mask excludes noisy tokens for past clips, future scenes, and actions from this update.
We normalize the memory features from the penultimate block to obtain a candidate state \(C_t\).
For each token \(i\), a shared MLP \(G_\theta\) compares the previous state with the candidate and predicts a scalar gate.
With bars denoting layer normalization and brackets denoting concatenation, we compute
\begin{equation}
 g_{t,i}=\operatorname{sigmoid}\!\left(
 G_\theta\!\left([\bar M_{t-1,i},\bar C_{t,i}]\right)\right).
 \label{eq:gate}
\end{equation}
Stacking the gates into \(g_t\) gives the gated residual update
\begin{equation}
 M_t=M_{t-1}+g_t\odot(C_t-M_{t-1}).
 \label{eq:update}
\end{equation}
A gate near zero preserves the previous token, while a gate near one replaces it with the candidate.
We initialize the gates to \(0.1\) and use the full candidate \(M_t=C_t\) for the first observation of each episode.

Historical recall, future prediction, and action generation attend to memory features at every layer.
In the final layer, all~three attend to the updated memory \(M_t\), which is carried forward to the next decision.
Historical recall encourages the model to retain information about past events, while future prediction and action generation encourage it to preserve information relevant to subsequent decisions.

\subsection{Historical Recall and Future Prediction}
\paragraph{Sampling past clips.}
Each recall query asks the World DiT to reconstruct a clip from a particular time in the past.
Let \(f_t\) be the frame index at decision \(t\).
A clip starts at an earlier memory update and contains five main-camera frames sampled at stride \(d\).
All five frames must precede the current observation, so the eligible start frames are
\begin{equation}
 \mathcal S_t=\{f_j\mid j<t,\ f_j+4d<f_t\}.
 \label{eq:eligible}
\end{equation}
To sample events throughout the trajectory, we divide the ordered starts into four consecutive groups \(\mathcal B_1,\ldots,\mathcal B_4\) of nearly equal size (Figure~\ref{fig:framework}b).
Writing \(I_f\) for the main-camera image at frame \(f\), we sample a start from each nonempty group and encode the corresponding clip as
\begin{equation}
 s_k\sim\operatorname{Unif}(\mathcal B_k),\quad
 Z_k=E\bigl(I_{s_k},I_{s_k+d},\ldots,I_{s_k+4d}\bigr).
 \label{eq:sample}
\end{equation}
When there are fewer than four eligible starts, some queries share a clip.
We omit the historical recall loss until the first complete clip is available.

\paragraph{Temporal cues for recall.}
To recall different clips from the same memory, the World DiT needs to know when each clip occurred.
With a temporal compression factor of four, the visual encoder maps each five-frame clip to two latent slices.
We assign them the timestamps of the first and last frames, \(f\in\{s_k,s_k+4d\}\).
For each slice, we record the time \(\tau_f\) since the episode began and the observation index \(n_f\), along with their offsets from the start of the clip.
For patch \(p\) of a noisy slice \(\widetilde Z_{k,f}\), the recall token is
\begin{equation}
 \begin{aligned}
 u_{k,f}&=(\tau_f,\ \tau_f-\tau_{s_k},\ n_f,\ n_f-n_{s_k}),\\
 H_{k,f,p}&=P_p(\widetilde Z_{k,f})+e_H+\phi(u_{k,f}).
 \end{aligned}
 \label{eq:history-time}
\end{equation}
Here \(P_p\) embeds the patch, \(e_H\) identifies a historical recall token, and \(\phi\) maps sinusoidal features of the four time coordinates through an MLP.
Rotary embeddings encode the slice's position relative to the current observation.

\paragraph{Joint modeling of past and future.}
The World DiT processes the four recall queries in parallel.
Each query attends to memory and its own noisy clip.
Queries cannot attend to one another, even when the sampled clips overlap (Figure~\ref{fig:framework}c).

At each decision, we sample one mask for all four queries.
Besides memory, the queries can read the anchor alone, the current views alone, or both, each with probability \(0.3\).
With probability \(0.1\), memory is their only source of clean visual information.
The memory update always uses all available views.

For future prediction, \(E\) encodes the current frame and subsequent frames from each camera.
The first latent slice represents the current observation and remains clean.
The remaining slices are the prediction targets.
The World DiT uses the same layers and output head to denoise the latents of both past and future clips.

\paragraph{Action generation.}
The Action DiT generates an action sequence over the same time horizon as the World DiT's visual predictions.
At each layer, action tokens attend to the World DiT's memory and visual features, including those of future scenes.
Neither action tokens nor future visual tokens attend to historical recall queries, allowing us to omit these queries at inference.

\subsection{Training and Inference}
We train the model for historical recall, future prediction, and action generation using conditional flow matching \citep{lipman2023flow}.
For a clean target \(z\), Gaussian noise \(\epsilon\sim\mathcal N(0,I)\), and a noise level \(\sigma\in[0,1]\), the noisy input and target velocity are
\begin{equation}
 z_\sigma=(1-\sigma)z+\sigma\epsilon,
 \qquad v^\star=\epsilon-z .
 \label{eq:flow}
\end{equation}
Past and future clips share a noise level within each example but receive independent noise samples.
We sample a separate noise level for actions.
For each objective \(r\), we minimize the weighted mean squared error between the predicted velocity \(\widehat v_r\) and the target velocity \(v_r^\star\),
\begin{equation}
 \mathcal L_r=\big\langle w_r(\sigma_r)(\widehat v_r-v_r^\star)^2
                 \big\rangle_{\mathrm{valid}} .
 \label{eq:branch}
\end{equation}
We average over valid target coordinates across the global batch, excluding missing views, unavailable historical clips, and unused action dimensions.
The weight \(w_r\) emphasizes intermediate noise levels.
We sum the three losses with equal weights to obtain
\begin{equation}
 \mathcal L = \mathcal L_{\text{historical recall}}
             +\mathcal L_{\text{future prediction}}
             +\mathcal L_{\text{action generation}} .
 \label{eq:joint}
\end{equation}

\paragraph{Learning from trajectories.}
We train on several trajectories in parallel and process each one in chronological order.
On each pass through a trajectory, we vary the first decision at which we apply the loss.
We first build up memory from the preceding observations, then carry it across optimization steps.
We stop gradients between decisions and reset the memory and first-frame anchor when a new episode begins.

\paragraph{Memory pretraining.}
We pretrain WorldMemory on roughly 3,500 hours of robot manipulation trajectories from InternData-A1 \citep{Tian_2026_CVPR} using the~joint~objective~in~Eq.~\eqref{eq:joint}.
At each decision, earlier observations in the same trajectory provide targets for historical recall, while later observations provide targets for future prediction.
This requires no additional annotations specifying which events the robot should remember.
Pretraining across diverse manipulation tasks strengthens the World~DiT's ability to jointly model the past, present, and future.

\paragraph{Inference.}
At each decision, the World DiT processes the current observations, the first-frame anchor, and the incoming memory in a single forward pass.
This pass updates the memory and caches the attention keys and values at each layer.
Both DiTs reuse this cache throughout denoising.
The updated memory \(M_t\) and the first-frame anchor carry historical information across decisions.
Since both are fixed in size, the additional computational cost of incorporating memory into the WAM remains constant per decision as the trajectory grows.

\section{Experiments}
\label{sec:experiments}
\subsection{Experimental Setup}
\paragraph{Benchmarks.}
RMBench tests whether a dual-arm robot can act on information that is no longer visible \citep{chen2026rmbenchmemorydependentroboticmanipulation}.
For example, the robot may need to return an object to its original location or uncover hidden objects in a specified order.
We train one policy jointly on all nine tasks using 50 demonstrations per task and report the task success rate over 100 episodes per task.

RoboMemArena tests whether a robot can keep track of the order and number of operations in a simulated kitchen \citep{robomemarena2025}.
We train one policy jointly on all 26 tasks using 100 demonstrations per task and evaluate it on 50 episodes per task.
The task success rate (TSR) measures how often the robot completes the entire task.
The cumulative success rate (CSR) measures the average fraction of stages it completes per episode.
All baseline scores in Tables~\ref{tab:rmb} and~\ref{tab:arena} are publicly reported.

\subsection{Benchmark Results}
\label{sec:mainresults}
\researchquestion{Q1. How well does WorldMemory perform on long-horizon manipulation tasks?}
WorldMemory achieves a success rate of \textbf{86.67\%} on \mbox{RMBench}, surpassing MemoryWAM, the strongest baseline, by \textbf{3.67 percentage points} (Table~\ref{tab:rmb}).

\begin{table}[!htb]
 \centering
 \setlength{\wmTableWidth}{\columnwidth}
 \caption{RMBench success rates. \(\dagger\) denotes per-task training.}
 \label{tab:rmb}
 \small\renewcommand{\arraystretch}{1.17}
 \begin{tabular*}{\wmTableWidth}{@{\extracolsep{\fill}\hspace{\tabcolsep}}lc}
 \toprule
 Method & Success (\%) \(\uparrow\)\\
 \midrule
 FastWAM \citep{yuan2026fastwamworldactionmodels} & 5.9\\
 X-VLA\specialist{} \citep{ICLR2026_630d2938} & 9.8\\
 \(\pi_{0.5}\) \citep{pmlr-v305-black25a} & 10.4\\
 MemoryVLA \citep{ICLR2026_1fa3d6cc} & 41.7\\
 Mem-0\specialist{} \citep{chen2026rmbenchmemorydependentroboticmanipulation} & 42.0\\
 EventVLA \citep{yang2026eventvla} & 67.8\\
 LingBot-VA\specialist{} \citep{li2026causalworldmodelingrobot} & 78.2\\
 EvoMem-VLA \citep{na2026evomemvlastateevolutionmemorylonghorizon} & 80.7\\
 MemoryWAM\specialist{} \citep{yang2026memorywamefficientworldaction} & 83.0\\
 \midrule
 \rowband WorldMemory w/o mem pretrain & \underline{85.22}\\
 \rowband WorldMemory w/ mem pretrain & \textbf{86.67}\\
 \bottomrule
 \end{tabular*}
\end{table}

On RoboMemArena, WorldMemory achieves \textbf{82.46\%} full-task success and \textbf{90.83\%} stage completion (Table~\ref{tab:arena}).
Its full-task success rate exceeds that of Astra (Codex), the strongest baseline, by \textbf{15.15 percentage points}.
Even without memory pretraining, WorldMemory outperforms Astra on both metrics, with an 8.54-point lead in full-task success.

\begin{table}[!htb]
 \centering
 \setlength{\wmTableWidth}{\columnwidth}
 \caption{RoboMemArena full-task and stage success (\%).}
 \label{tab:arena}
 \small\renewcommand{\arraystretch}{1.17}
 \begin{tabular*}{\wmTableWidth}{@{\extracolsep{\fill}\hspace{\tabcolsep}}lcc}
 \toprule Method & TSR \(\uparrow\) & CSR \(\uparrow\)\\
 \midrule
 \(\pi_{0.5}\) \citep{pmlr-v305-black25a} & 21.5 & 38.7\\
 HiF-VLA \citep{Lin_2026_CVPR} & 16.9 & 39.8\\
 MemoryVLA \citep{ICLR2026_1fa3d6cc} & 15.0 & 35.3\\
 MemER \citep{ICLR2026_9da515b1} & 27.3 & 49.1\\
 FrameSamp+Modul \citep{pmlr-v306-dai26c} & 46.2 & 63.9\\
 PrediMem \citep{robomemarena2025} & 38.5 & 55.2\\
 RoboFoundry \citep{liang2026robofoundrysystemaspolicyevolutionselflearning} & 53.50 & 72.80\\
 HarnessWAM \citep{gu2026harnesswambridgingpredictiondeliberation} & 59.60 & 69.90\\
 Astra (Codex) \citep{jedlicki2026frontier} & 67.31 & 85.46\\
 \midrule
 \rowband WorldMemory w/o mem pretrain & \underline{75.85} & \underline{86.21}\\
 \rowband WorldMemory w/ mem pretrain & \textbf{82.46} & \textbf{90.83}\\
 \bottomrule
 \end{tabular*}
\end{table}

Together, these results show that WorldMemory excels at long-horizon tasks that require robots to remember what they have seen and done.
Memory pretraining further improves success rates on both benchmarks, suggesting that it strengthens the World DiT's long-term memory and its ability to model the past, present, and future together.

\subsection{Ablation Studies}
For the ablations and memory analyses, we use policies trained on RMBench without memory pretraining.

\begin{figure}[!htb]
 \centering
 \includegraphics[width=\linewidth]{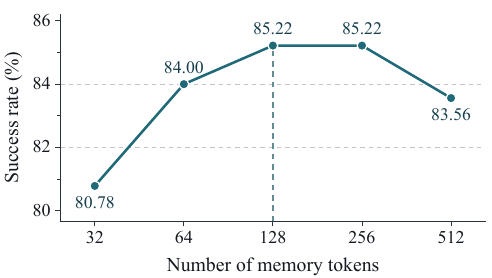}
 \caption{RMBench success plateaus at 128 memory tokens and declines at 512.}
 \label{fig:capacity}
\end{figure}

\researchquestion{Q2. How does memory capacity affect task success?\label{sec:capacity}}
We vary the number of memory tokens while keeping the update rule and training objective fixed.
Success rises from 80.78\% with 32 tokens to 84.00\% with 64 and 85.22\% with 128 (Figure~\ref{fig:capacity}).
Doubling the number of tokens to 256 leaves success unchanged.
With 512 tokens, success falls to 83.56\%.
One possible explanation is that a larger set of memory tokens draws attention away from features of the current scene.
We choose \textbf{128 tokens} because they match the success rate of 256 while halving the storage required for the recurrent state.

\begin{figure*}[!t]
 \centering
 \includegraphics[width=\textwidth]{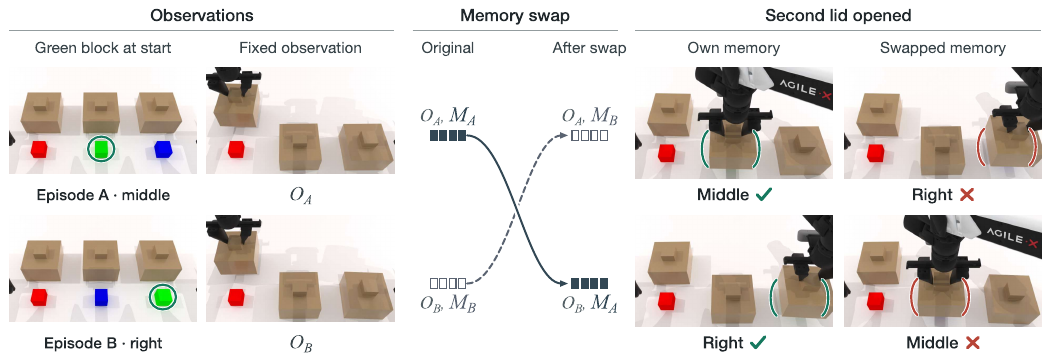}
 \caption{Changing only the incoming memory reverses which lid the robot opens in each episode.}
 \label{fig:exchange}
\end{figure*}

{\clubpenalty=10000
\researchquestion{Q3. What does historical recall contribute?\label{sec:components}}
Historical recall yields the largest gain in Table~\ref{tab:components}, raising success from 59.33\% to 81.22\% (\textbf{21.89 percentage points}).
Both policies use the same recurrent architecture and inputs at inference.
During training, historical recall requires the World DiT to reconstruct past clips from memory.
This encourages it to remember events that have little bearing on the next action but may prove crucial several decisions later.\par}

\begin{table}[!htb]
 \centering
 \setlength{\wmTableWidth}{\columnwidth}
 \caption{Each row adds one component to the preceding RMBench policy. Gains are in percentage points.}
 \label{tab:components}
 \small\renewcommand{\arraystretch}{1.1}
 \begin{tabular*}{\wmTableWidth}{@{\extracolsep{\fill}\hspace{\tabcolsep}}lcc}
 \toprule Model & Success (\%) \(\uparrow\) & Gain (pp)\\
 \midrule
 Base WAM & 34.33 & ---\\
 \(+\) Executed action history & 52.33 & +18.00\\
 \(+\) Gated residual memory & 59.33 & +7.00\\
 \(+\) Historical recall & 81.22 & +21.89\\
 \rowband \(+\) First-frame anchor & \textbf{85.22} & +4.00\\
 \bottomrule
 \end{tabular*}
\end{table}

The 18.00-point gain from recent actions suggests that knowing what the robot just did helps it interpret ambiguous views.
Gated memory extends this context beyond the last action sequence.
The first-frame anchor helps the robot judge what has changed since the task began.

\paragraph{Alternative memory mechanisms.}
We use the same WAM backbone architecture for all four policies in Table~\ref{tab:alternatives} and vary only the long-term memory mechanism.
The memory bank variant adapts the retrieval mechanism of MemoryVLA \citep{ICLR2026_1fa3d6cc}.
It uses the current views and instruction to retrieve 128 tokens from a bank of pooled visual features.
Our test-time training (TTT) variant uses the weights of a small model as memory \citep{pmlr-v267-sun25h}.
At each observation, we update these weights with one self-supervised gradient step and read out 128 tokens.
Inspired by the gist tokens in MemoryWAM \citep{yang2026memorywamefficientworldaction}, the compression variant represents each past multiview observation with eight tokens.

\begin{table}[!htb]
 \centering
 \setlength{\wmTableWidth}{\columnwidth}
 \caption{Long-term memory mechanisms on RMBench.}
 \label{tab:alternatives}
 \small\renewcommand{\arraystretch}{1.1}
 \begin{tabular*}{\wmTableWidth}{@{\extracolsep{\fill}\hspace{\tabcolsep}}lc}
 \toprule Mechanism & Success (\%) \(\uparrow\)\\
 \midrule
 Memory bank + retrieval & 58.67\\
 Test-time training & 56.78\\
 Frame token compression & 60.00\\
 \midrule
 \rowband WorldMemory & \textbf{85.22}\\
 \bottomrule
 \end{tabular*}
\end{table}

{\interlinepenalty=10000
WorldMemory outperforms frame token compression, the strongest alternative, by \textbf{25.22 percentage points}.
All three alternatives encode history outside the World DiT.
Frame compression covers the full trajectory but summarizes each observation independently.
In WorldMemory, the World DiT uses its native memory for both historical recall and future prediction.
These results highlight the benefits of integrating memory into world modeling for long-horizon manipulation.\par}

\subsection{Memory Use and Retention}
\label{sec:exchange}
\researchquestion{Q4. Does the robot act on what it remembers?}
We isolate the role of recurrent memory by studying policies in which the memory tokens are the only source of visual history.
In \emph{Cover Blocks}, the robot covers three colored blocks with identical lids.
It must uncover red first, then green, then blue.
Once red is visible, the two remaining lids look alike.
Which one the robot should lift next depends on where it saw green.

\paragraph{A single memory swap.}
In Figure~\ref{fig:exchange}, red starts on the left in both episodes.
Green starts in the middle in A and on the right in B.
Before the second opening, we swap the incoming memories, pairing \(O_A\) with \(M_B\) and \(O_B\) with \(M_A\).
Within each episode, we hold the observation, instruction, robot state, recent actions, and denoising noise fixed.

{\interlinepenalty=10000
With its own memory, the robot uncovers green in both episodes.
After the swap, it lifts the right lid in A and the middle lid in B, revealing blue in both.
\textbf{Each choice would have been correct in the other episode.}
With all other inputs fixed, the reversal shows that the robot chooses a lid based on where it remembers seeing green.\par}

\paragraph{Repeated memory interventions.}
We pair 100 episodes of \emph{Cover Blocks} with 100 of \emph{Swap T}.
In \emph{Swap T}, the robot lifts both T-shaped blocks and must remember their original positions and orientations to exchange their poses.

We record the memory states during normal execution and rerun each episode twice.
At every decision after the first, we either replace \(M_{t-1}\) with the memory recorded at the same decision in the paired episode (\emph{cross-task swap}) or set \(M_{t-1}\) to zero (\emph{zero memory}).
If the paired episode ends earlier, we reuse its final state.
The robot continues to receive its own observations and recent actions.

\begin{table}[!htb]
 \centering
 \caption{Drop in task success relative to normal execution on the same 100 episodes per task.}
 \label{tab:intervention}
 \small
 \definecolor{wmdrop}{RGB}{161,59,42}
 \setlength{\wmTableWidth}{\dimexpr\columnwidth-6\tabcolsep\relax}
 \renewcommand{\arraystretch}{1.25}
 \newcommand{\srDrop}[1]{%
   \makebox[27pt][l]{\rlap{\textcolor{wmdrop!12}{\rule[.8pt]{27pt}{4.4pt}}}%
     \textcolor{wmdrop!75}{\rule[.8pt]{#1\dimexpr27pt/100\relax}{4.4pt}}}%
   \hspace{4pt}\textcolor{wmdrop}{\raisebox{.9pt}{\(\boldsymbol{\downarrow}\)}}\hspace{1.5pt}#1\%}
 \begin{tabular}{lcc}
 \toprule
 & \multicolumn{2}{c}{\textbf{Relative drop in success rate}}\\
 \cmidrule(lr){2-3}
 \makebox[.28\wmTableWidth][l]{Task} &
 \makebox[.36\wmTableWidth]{Cross-task swap} &
 \makebox[.36\wmTableWidth]{Zero memory}\\
 \midrule
 Cover Blocks & \srDrop{88.89} & \srDrop{84.85}\\
 Swap T & \srDrop{70.45} & \srDrop{65.91}\\
 \bottomrule
 \end{tabular}
\end{table}

Repeatedly swapping or zeroing memory sharply reduces success on both tasks (Table~\ref{tab:intervention}).
Together with the reversal in Figure~\ref{fig:exchange}, these results show that native memory guides individual decisions and is critical to completing these long-horizon tasks.
Once the relevant cues disappear, the robot relies on this memory for information that its current views and recent actions alone cannot reliably provide.

\newsavebox{\retentionplot}
\begin{lrbox}{\retentionplot}
\begin{minipage}{\columnwidth}
 \captionsetup{type=figure}
 \centering
 \includegraphics[width=.89\linewidth]{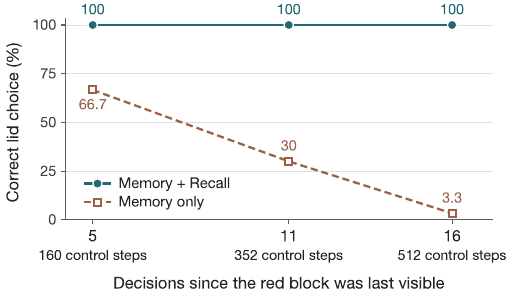}
 \caption{Accuracy in locating the hidden red block as the number of intervening decisions increases.}
 \label{fig:retention}
\end{minipage}
\end{lrbox}

\begin{figure*}[!t]
 \centering
 \includegraphics[width=.94\textwidth]{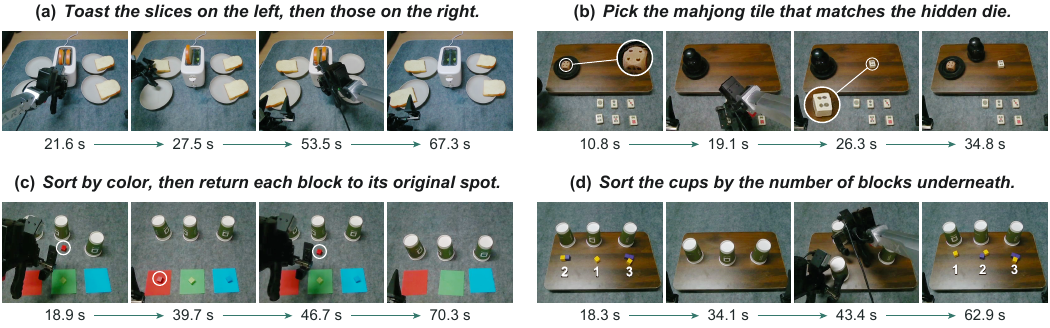}
 \caption{WorldMemory on four real-world tasks.}
 \label{fig:real}
\end{figure*}

{\interlinepenalty=10000
\researchquestion{Q5. Does historical recall reduce forgetting?\label{sec:retention}}
To test how well the robot remembers a location across successive updates, we examine which lid it opens first in \emph{Cover Blocks}.\par}

{\widowpenalty=10000
The robot covers the blocks from left to right and must uncover red first.
When red is on the right, the robot covers it last and returns to it after 5 decisions.
When red is in the middle, 11 decisions intervene.
When red is on the left, the robot must cover both other blocks before returning to red, a gap of 16 decisions.
Once the red block is covered, its location is temporarily irrelevant as the robot continues to cover the remaining blocks, yet it determines which lid the robot must open first.\par}

At each interval, we compare policies trained with and without historical recall on the same 30 episodes.
We score the first choice as correct if lifting the lid reveals the red block.

\begin{figure}[!htb]
 \centering
 \usebox{\retentionplot}
\end{figure}

Without historical recall, accuracy falls from 66.7\% after 5 decisions to 30.0\% after 11 and 3.3\% after 16 (Figure~\ref{fig:retention}).
With historical recall, the robot chooses the correct lid in \textbf{all 90 trials}.
At the longest interval of 16 decisions, the robot opens the correct lid in all 30 trials with historical recall, compared with just 1 of 30 without it.
These results show that training with historical recall reduces forgetting as the robot updates its memory with new observations.

\subsection{Real-World Experiments}
\label{sec:real}
\researchquestion{Q6. How does WorldMemory perform on a real robot?}
For each task in Figure~\ref{fig:real}, we run 30 trials per policy on a dual-arm robot.
In task~(a), all four slices are back on their plates after the first batch, so the robot must remember which pair it has toasted.
The other tasks test memory for a die roll~(b), the original locations of three blocks~(c), and the number of blocks hidden under each cup~(d).

\begin{table}[!htb]
 \centering
 \caption{Success rates (\%) on the four tasks in Figure~\ref{fig:real}.}
 \label{tab:real}
 \setlength{\wmTableWidth}{\columnwidth}
 \small\setlength{\tabcolsep}{1.85pt}
 \renewcommand{\arraystretch}{1.23}
 \begin{tabular*}{\wmTableWidth}{@{\extracolsep{\fill}\hspace{\tabcolsep}}lccccc}
 \toprule
 Method & (a) & (b) & (c) & (d) & Mean \(\uparrow\)\\
 \midrule
 \(\pi_{0.5}\) {\fontsize{8}{10}\selectfont\citep{pmlr-v305-black25a}} & \phantom{0}6.67 & \phantom{0}0.00 & \phantom{0}0.00 & 13.33 & \phantom{0}5.00\\
 \(\pi_{0.6}\)-Mem {\fontsize{8}{10}\selectfont\citep{torne2026memmultiscaleembodiedmemory}} & \underline{53.33} & \underline{36.67} & \underline{23.33} & \underline{50.00} & \underline{40.83}\\
 Phoenix {\fontsize{8}{10}\selectfont\citep{zheng2026phoenixlearningscenestructure}} & 23.33 & \phantom{0}6.67 & \phantom{0}6.67 & 20.00 & 14.17\\
 \midrule
 \rowband \textbf{WorldMemory} & \textbf{86.67} & \textbf{60.00} & \textbf{63.33} & \textbf{73.33} & \textbf{70.83}\\
 \bottomrule
 \end{tabular*}
\end{table}

WorldMemory achieves the highest success rate on all four tasks (Table~\ref{tab:real}).
Its mean of \textbf{70.83\%} exceeds that of the strongest baseline, \mbox{\(\pi_{0.6}\)-Mem}, by \textbf{30 percentage points}.
Task~(c) shows the largest gap (63.33\% vs.\ 23.33\%).
After sorting, each block sits on the card of its own color regardless of where it started.
To put the blocks back, the robot must remember which cup originally hid each one.

\section{Conclusion}\label{sec:conclusion}
WorldMemory treats past interactions as part of the world a robot learns to model.
During training, a single World DiT uses its native memory for both historical recall and future prediction.
At inference, it updates a fixed number of memory tokens without recall queries, so the cost of processing history per decision does not grow with trajectory length.
WorldMemory leads on \mbox{RMBench}, RoboMemArena, and all four real-world tasks, with further benchmark gains from memory pretraining.
Our experiments show that historical recall helps the model retain information that is irrelevant to the current decision but crucial for actions many steps later.

\clearpage
\section*{AI Use Statement}
We used AI tools to assist with writing project code and drafting the manuscript.

\section*{Impact Statement}
This paper presents work whose goal is to advance the field of Machine Learning.
There are many potential societal consequences of our work, none of which we feel must be specifically highlighted here.

\bibliography{references}
\bibliographystyle{icml2027}

\clearpage
\appendix
\onecolumn
\section{Per-Task Results}
\label{app:tasks}
After memory pretraining, we fine-tune one WorldMemory policy on all nine RMBench tasks and another on all 26 RoboMemArena tasks. The means below correspond to the last rows of Tables~\ref{tab:rmb} and~\ref{tab:arena}.

\begin{table}[!ht]
 \centering
 \caption{RMBench success rates over 100 episodes per task.}
 \label{tab:rmbench-tasks}
 \small
 \setlength{\wmTableWidth}{\linewidth}
 \renewcommand{\arraystretch}{1.24}
 \begin{tabular*}{\wmTableWidth}{@{\extracolsep{\fill}\hspace{\tabcolsep}}llc}
 \toprule
 Task & Goal & Success (\%)\\
 \midrule
Observe and Pick Up & Pick up the object that matches the hidden reference. & \phantom{0}44.00\\
Rearrange Blocks & Move the center block to the free mat, press the button, then center the other block. & 100.00\\
Put Back Block & Move the block to the center, press the button, then return it to its original mat. & 100.00\\
Swap Blocks & Exchange two blocks using the empty tray. & 100.00\\
Swap T & Exchange the positions and orientations of two T-shaped blocks. & 100.00\\
\addlinespace[2pt]
Battery Try & Find the pair of battery orientations that activates the gauge. & \phantom{0}90.00\\
Blocks Ranking Try & Test different orders of three colored blocks until one succeeds. & \phantom{0}98.00\\
Cover Blocks & Cover the blocks from left to right, then uncover red, green, and blue in order. & 100.00\\
Press Button & Press the two buttons according to the displayed counts, then confirm. & \phantom{0}48.00\\
\midrule
\rowband \textbf{Mean} &  & \textbf{\phantom{0}86.67}\\
 \bottomrule
 \end{tabular*}
\end{table}

\begin{table}[!ht]
 \centering
 \caption{RoboMemArena task success rate (TSR) and cumulative success rate (CSR) over 50 episodes per task.}
 \label{tab:arena-tasks}
 \small
 \setlength{\wmTableWidth}{\linewidth}
 \renewcommand{\arraystretch}{1.22}
 \begin{tabular*}{\wmTableWidth}{@{\extracolsep{\fill}\hspace{\tabcolsep}}lclcc}
 \toprule
 Category & ID & Goal & TSR (\%) & CSR (\%)\\
 \midrule
\multirow{4}{*}[-0.44pt]{Sequence} & 1 & Put cookies and then tomato sauce in the basket. & 100.00 & 100.00\\
 & 2 & Put butter and then popcorn in the basket. & 100.00 & 100.00\\
 & 3 & Put cream cheese and then chocolate pudding in the basket. & 100.00 & 100.00\\
 & 22 & Pour sauce over the cookies twice, then put them in the microwave. & 100.00 & 100.00\\
\specialrule{0.3pt}{1.8pt}{1.8pt}
\multirow{11}{*}[-0.44pt]{Occlusion} & 4 & Inspect the drawers and put butter in the occupied one. & \phantom{0}36.00 & \phantom{0}85.00\\
 & 5 & Inspect the drawers and put butter in the empty one. & \phantom{0}80.00 & \phantom{0}85.50\\
 & 11 & Put cookies in the top drawer and butter in the middle drawer. & \phantom{0}72.00 & \phantom{0}90.00\\
 & 12 & Put cookies and then chocolate pudding in the middle drawer. & 100.00 & 100.00\\
 & 13 & Put cookies and then butter in the middle drawer. & 100.00 & 100.00\\
 & 14 & Put cookies in the top drawer and chocolate pudding in another. & \phantom{0}74.00 & \phantom{0}90.00\\
 & 17 & Put butter and then chocolate pudding in the middle drawer. & \phantom{0}78.00 & \phantom{0}92.67\\
 & 20 & Put cookies and then chocolate pudding in the microwave. & 100.00 & 100.00\\
 & 21 & Put butter and then chocolate pudding in the microwave. & 100.00 & 100.00\\
 & 23 & Put cream cheese and then popcorn in the microwave. & 100.00 & 100.00\\
 & 24 & Put cookies and then popcorn in the microwave. & 100.00 & 100.00\\
\specialrule{0.3pt}{1.8pt}{1.8pt}
\multirow{7}{*}[-0.44pt]{Counting} & 6 & Pour sauce over the cookies twice and place the bottle in the drainer. & \phantom{0}82.00 & \phantom{0}87.33\\
 & 7 & Pour sauce into the pan twice and place the bottle in the drainer. & \phantom{0}66.00 & \phantom{0}88.67\\
 & 8 & Put chocolate pudding in the pan and pour sauce over it twice. & \phantom{0}78.00 & \phantom{0}93.00\\
 & 9 & Put butter in the pan and pour sauce over it twice. & \phantom{0}56.00 & \phantom{0}89.00\\
 & 10 & Pour wine into the mug twice. & \phantom{0}82.00 & \phantom{0}93.33\\
 & 15 & Put butter in the pan and pour milk over it twice. & 100.00 & 100.00\\
 & 16 & Pour milk into the mug twice and place the carton in the drainer. & 100.00 & 100.00\\
\specialrule{0.3pt}{1.8pt}{1.8pt}
\multirow{4}{*}[-0.44pt]{Transfer} & 18 & Transfer chocolate pudding and then butter between cabinets. & \phantom{0}96.00 & \phantom{0}97.00\\
 & 19 & Move sauce, milk, and orange juice to the second cabinet in order. & \phantom{0}14.00 & \phantom{0}36.00\\
 & 25 & Move butter and then cream cheese from one plate to the other. & \phantom{0}90.00 & \phantom{0}92.00\\
 & 26 & Transfer chocolate pudding and then cream cheese between plates. & \phantom{0}40.00 & \phantom{0}42.00\\
\midrule
\rowband \textbf{Mean} &  &  & \textbf{\phantom{0}82.46} & \textbf{\phantom{0}90.83}\\
 \bottomrule
 \end{tabular*}
\end{table}

\clearpage
\section{Implementation Details}
\label{app:implementation}
\subsection{Model Architecture}
At each layer of the two DiTs (Table~\ref{tab:experts}), action tokens attend to world tokens. We mask attention in the reverse direction.

\begin{table}[!ht]
 \centering
 \caption{Dimensions of the two DiTs. Both project queries, keys, and values into a shared 3,072-dimensional space.}
 \label{tab:experts}
 \small
 \setlength{\wmTableWidth}{\linewidth}
 \renewcommand{\arraystretch}{1.16}
 \begin{tabular*}{\wmTableWidth}{@{\extracolsep{\fill}\hspace{\tabcolsep}}lccccc}
 \toprule
 Transformer & Blocks & Hidden width & Feed-forward width & Heads & Head dimension\\
 \midrule
 World DiT & 30 & 3,072 & 14,336 & 24 & 128\\
 Action DiT & 30 & 1,024 & 4,096 & 24 & 128\\
 \bottomrule
 \end{tabular*}
\end{table}

\paragraph{Visual tokens.}
For each \(256\times256\) view, the Wan VAE and Phoenix CS-VAE each produce a \(16\times16\times48\) tensor per latent slice. We concatenate the channels and project nonoverlapping \(2\times2\) patches into 64 tokens. RMBench and the real robot use a head camera and two wrist cameras. RoboMemArena uses a front camera and one wrist camera.

\paragraph{Memory and anchor.}
We initialize each episode with 128 learned memory tokens and 64 anchor tokens from the first main-camera image. The gate in Eq.~\eqref{eq:gate} has 256 hidden units with SiLU activation, zero initial output weights, and an initial bias of \(\log(0.1/0.9)\). We compute Eq.~\eqref{eq:update} in FP32 and store the memory in BF16.

\paragraph{Language, state, and actions.}
We embed language, state, and recent actions in 4,096 dimensions. Frozen UMT5-XXL supplies up to 128 instruction tokens. Eight learned tokens identify the robot to the Action DiT. We supervise 14 of 80 action coordinates on RMBench and the real robot (z-score normalization) and seven on RoboMemArena (min--max scaling).

\subsection{Training and Inference}
\paragraph{Temporal sampling.}
One epoch of memory pretraining on InternData-A1 spans 46,646 updates. We sample decisions every 32 frames with starting offsets \(0,8,16,24\) on four successive passes. Each of four past clips contains five main-camera frames sampled ten frames apart. Together they yield eight latent slices (512 recall tokens). For each view, we encode frames at offsets \(0,4,\ldots,32\) into three slices, keep the first clean, and predict the other two alongside 32 actions.

\paragraph{Optimization.}
We use BF16 and AdamW (\(\beta_1=0.9,\ \beta_2=0.95\), weight decay \(0.01\), gradient norm limit \(1.0\)). Each run starts with a fresh optimizer and uses 5\% linear warmup followed by cosine decay to \(5\times10^{-7}\) (Table~\ref{tab:training-config}).

\begin{table}[!ht]
 \centering
 \caption{Training schedules. The global batch size counts decisions per optimizer update, one per active trajectory.}
 \label{tab:training-config}
 \small
 \setlength{\wmTableWidth}{\linewidth}
 \renewcommand{\arraystretch}{1.16}
 \begin{tabular*}{\wmTableWidth}{@{\extracolsep{\fill}\hspace{\tabcolsep}}lcccc}
 \toprule
 Setting & Global batch size & Peak learning rate & Warmup steps & Scheduled steps\\
 \midrule
 InternData-A1 & 1,024 & \(5\times10^{-5}\) & 2,332 & 46,646\\
 \midrule
 RMBench & 256 & \(5\times10^{-5}\) & 2,500 & 50,000\\
 RoboMemArena & 256 & \(5\times10^{-5}\) & 2,500 & 50,000\\
 Real-world tasks & 256 & \(5\times10^{-5}\) & 2,500 & 50,000\\
 \bottomrule
 \end{tabular*}
\end{table}

\paragraph{Noise schedules.}
We draw \(u\sim\mathcal U(0,1)\) independently for vision (\(s=6\)) and actions (\(s=1\)). In Eqs.~\eqref{eq:flow} and~\eqref{eq:branch}, we use
\begin{equation}
 \sigma_s(u)=\frac{su}{1+(s-1)u},\qquad
 w_s(\sigma)=\frac{\exp\!\left[-2(\sigma-1/2)^2\right]-\exp(-1/2)}{Z_s}.
 \label{eq:app-noise}
\end{equation}
Here \(Z_s\) is the mean of the numerator at \(\sigma_s(j/1000)\) for \(j=1,\ldots,1000\). At inference, we hold memory fixed as \(u\) decreases uniformly from one to zero. We use ten Euler steps in simulation and four on the real robot to reduce latency.

\paragraph{Real-time chunking (RTC).}
To simulate inference delays during real-world fine-tuning, we sample a prefix length uniformly from 0 to 12 steps. We keep this prefix of the 32-step action chunk noise-free and apply the action flow matching loss only to subsequent valid actions. Every 16 control steps, as in training, WorldMemory updates its memory from the latest views, robot state, and recent actions. While the robot executes the 12 queued actions, the policy holds them fixed as the new chunk's prefix during denoising. It appends only the next 16 actions, so execution continues without interruption.
\end{document}